\PassOptionsToPackage{unicode}{hyperref}
\PassOptionsToPackage{hyphens}{url}
\PassOptionsToPackage{dvipsnames,svgnames,x11names}{xcolor}
\documentclass[
  12pt]{article}

\usepackage{amsmath,amssymb}
\usepackage{iftex}
\ifPDFTeX
  \usepackage[T1]{fontenc}
  \usepackage[utf8]{inputenc}
  \usepackage{textcomp} % provide euro and other symbols
\else % if luatex or xetex
  \usepackage{unicode-math}
  \defaultfontfeatures{Scale=MatchLowercase}
  \defaultfontfeatures[\rmfamily]{Ligatures=TeX,Scale=1}
\fi
\usepackage{lmodern}
\ifPDFTeX\else  
\fi
\IfFileExists{upquote.sty}{\usepackage{upquote}}{}
\IfFileExists{microtype.sty}{% use microtype if available
  \usepackage[]{microtype}
  \UseMicrotypeSet[protrusion]{basicmath} % disable protrusion for tt fonts
}{}
\makeatletter
\@ifundefined{KOMAClassName}{% if non-KOMA class
  \IfFileExists{parskip.sty}{%
    \usepackage{parskip}
  }{% else
    \setlength{\parindent}{0pt}
    \setlength{\parskip}{6pt plus 2pt minus 1pt}}
}{% if KOMA class
  \KOMAoptions{parskip=half}}
\makeatother
\usepackage{xcolor}
\makeatletter
\ifx\paragraph\undefined\else
  \let\oldparagraph\paragraph
  \renewcommand{\paragraph}{
    \@ifstar
      \xxxParagraphStar
      \xxxParagraphNoStar
  }
  \newcommand{\xxxParagraphStar}[1]{\oldparagraph*{#1}\mbox{}}
  \newcommand{\xxxParagraphNoStar}[1]{\oldparagraph{#1}\mbox{}}
\fi
\ifx\subparagraph\undefined\else
  \let\oldsubparagraph\subparagraph
  \renewcommand{\subparagraph}{
    \@ifstar
      \xxxSubParagraphStar
      \xxxSubParagraphNoStar
  }
  \newcommand{\xxxSubParagraphStar}[1]{\oldsubparagraph*{#1}\mbox{}}
  \newcommand{\xxxSubParagraphNoStar}[1]{\oldsubparagraph{#1}\mbox{}}
\fi
\makeatother

\usepackage{longtable,booktabs,array}
\usepackage{calc} % for calculating minipage widths
\usepackage{etoolbox}
\makeatletter
\patchcmd\longtable{\par}{\if@noskipsec\mbox{}\fi\par}{}{}
\makeatother
\IfFileExists{footnotehyper.sty}{\usepackage{footnotehyper}}{\usepackage{footnote}}
\makesavenoteenv{longtable}
\usepackage{graphicx}
\makeatletter
\def\maxwidth{\ifdim\Gin@nat@width>\linewidth\linewidth\else\Gin@nat@width\fi}
\def\maxheight{\ifdim\Gin@nat@height>\textheight\textheight\else\Gin@nat@height\fi}
\makeatother
\setkeys{Gin}{width=\maxwidth,height=\maxheight,keepaspectratio}
\makeatletter
\def\fps@figure{htbp}
\makeatother

\makeatletter
\@ifpackageloaded{caption}{}{\usepackage{caption}}
\AtBeginDocument{%
\ifdefined\contentsname
  \renewcommand*\contentsname{Table of contents}
\else
  \newcommand\contentsname{Table of contents}
\fi
\ifdefined\listfigurename
  \renewcommand*\listfigurename{List of Figures}
\else
  \newcommand\listfigurename{List of Figures}
\fi
\ifdefined\listtablename
  \renewcommand*\listtablename{List of Tables}
\else
  \newcommand\listtablename{List of Tables}
\fi
\ifdefined\figurename
  \renewcommand*\figurename{Figure}
\else
  \newcommand\figurename{Figure}
\fi
\ifdefined\tablename
  \renewcommand*\tablename{Table}
\else
  \newcommand\tablename{Table}
\fi
}
\@ifpackageloaded{float}{}{\usepackage{float}}
\floatstyle{ruled}
\@ifundefined{c@chapter}{\newfloat{codelisting}{h}{lop}}{\newfloat{codelisting}{h}{lop}[chapter]}
\floatname{codelisting}{Listing}

\makeatother
\makeatletter
\@ifpackageloaded{caption}{}{\usepackage{caption}}
\@ifpackageloaded{subcaption}{}{\usepackage{subcaption}}
\makeatother

\usepackage{lineno}

\ifLuaTeX
  \usepackage{selnolig}  % disable illegal ligatures
\fi
\usepackage[authoryear]{natbib}
\usepackage{bookmark}

\IfFileExists{xurl.sty}{\usepackage{xurl}}{} % add URL line breaks if available
\hypersetup{
  pdftitle={Heterogeneous Knockoffs},
  pdfauthor={Evan Mason; Zhe Fei},
  pdfkeywords={Nonparametric, Knockoffs},
  colorlinks=true,
  linkcolor={blue},
  filecolor={Maroon},
  citecolor={Blue},
  urlcolor={Blue},
  pdfcreator={LaTeX via pandoc}}

\providecommand{\doi}[1]{\href{https://doi.org/#1}{doi:\nolinkurl{#1}}}

\newcommand{\anon}{1}

\newcommand{\BlackBox}{\rule{1.5ex}{1.5ex}}  % end of proof
\ifdefined\proof
    \renewenvironment{proof}{\par\noindent{\bf Proof\ }}{\hfill\BlackBox\\[2mm]}
\else
    \newenvironment{proof}{\par\noindent{\bf Proof\ }}{\hfill\BlackBox\\[2mm]}
\fi

\usepackage{csquotes}

\usepackage{algorithm} 
\usepackage{algpseudocode} 
\usepackage{algcompatible}
\algnewcommand\INPUT{\item[\textbf{Input:}]}%
\algnewcommand\OUTPUT{\item[\textbf{Output:}]}%

\algdef{SE}[SUBALG]{Indent}{EndIndent}{}{\algorithmicend\ }%
\algtext*{Indent}
\algtext*{EndIndent}

\usepackage{setspace}
\usepackage{etoolbox}

\AtBeginEnvironment{algorithmic}{\setstretch{1.4}} 

\def\wt{\widetilde}

\newcommand{\beq}{\begin{equation}}
	\newcommand{\eeq}{\end{equation}}
\newcommand{\bea}{\begin{eqnarray}}
	\newcommand{\eea}{\end{eqnarray}}
\newcommand{\beas}{\begin{eqnarray*}}
	\newcommand{\eeas}{\end{eqnarray*}}

\newcommand{\bct}{\begin{center}}
	\newcommand{\ect}{\end{center}}

\newcommand{\bU}{ {\bf U} }

\newcommand{\bX}{ {\bf X} }
\newcommand{\by}{ {\bf y} }

\newcommand{\bz}{\mathbf{z}}

\makeatletter
\newcommand*\bigcdot{\mathpalette\bigcdot@{.5}}
\newcommand*\bigcdot@[2]{\mathbin{\vcenter{\hbox{\scalebox{#2}{$\m@th#1\bullet$}}}}}
\makeatother

\def\bU{\mathbf{U}}

\def\bX{\mathbf{X}}

\begin{document}

\def\spacingset#1{\renewcommand{\baselinestretch}%
{#1}\small\normalsize} \spacingset{1}

%%%%%%%%%%%%%%%%%%%%%%%%%%%%%%%%%%%%%%%%%%%%%%%%%%%%%%%%%%%%%%%%%%%%%%%%%%%%%%

\if1\anon
{
  \title{\bf PRISM Knockoff Importance Measures for Heterogeneous Data}
  \author{Evan Mason
    and 
    Zhe Fei\\
    Department of Statistics, University of California Riverside}
  \maketitle
} \fi

\if0\anon
{
  \bigskip
  \bigskip
  \bigskip
  \begin{center}
    {\LARGE\bf PRISM Knockoff Importance Measures for Heterogeneous Data}
\end{center}
  \medskip
} \fi

\begin{abstract}
Knockoff filters compare importance scores for original predictors and their knockoff copies. We propose PRISM (Persistent Regularized Integrated Sensitivity Measure), a predictor-level importance score for mixed continuous and categorical inputs. Continuous-predictor scores use derivatives or finite differences; categorical-predictor scores use frequency-weighted standard deviations of fitted predictions across levels, which is invariant to reference coding for an equivalent fitted function. We propose PRISM scores for neural-networks that are averaged along a regularized training path. In additive linear models, PRISM scores quantify each predictor’s fitted contribution for both continuous and categorical inputs. We evaluate PRISM with neural networks and XGBoost for continuous, count, and categorical responses through extensive numerical experiments. Both power and FDR are evaluated to illustrate the advantages of our proposed methods.

\end{abstract}
\vfill

\newpage
\spacingset{1.45}

\maketitle

\section{Introduction}

The knockoff method creates synthetic predictors that mimic the distribution of the original predictors. These knockoffs serve as negative controls for comparing each original predictor with its knockoff copy. Knockoffs were introduced by \citet{barber2015controlling} in the fixed-$X$ setting, in which the design matrix is treated as fixed, the outcome is assumed to follow a Gaussian linear model, and the construction requires $n \geq 2p$. \citet{candes2018panning} subsequently proposed the Model-X framework, which instead leaves the conditional law of $\by$ given $\bX$ unspecified and assumes the joint predictor distribution is known, with no constraint on $n$ relative to $p$. Within Model-X, exact knockoffs are available in closed form when $\bX$ is Gaussian; when only the first two moments of $[\bX,\wt{\bX}]$ are matched, the resulting construction is referred to as second-order knockoffs, and it is the construction we use throughout this paper.
More recently, methods such as Deep Knockoffs \citep{romano2020deep}, KnockoffGAN \citep{jordon2018knockoffgan}, and auto-encoding generators \citep{liu2018auto} use deep generative models to approximate the knockoff distribution under less restrictive assumptions.

Categorical predictors, such as race/ethnicity,  treatment group in clinical studies and education or income levels, commonly occur alongside continuous measurements. This motivates importance measures that summarize each categorical predictor as a whole and permit comparison with continuous predictors. We consider variable selection in this mixed-predictor setting, with the aim of identifying relevant predictors while controlling the false discovery rate (FDR). 

However, literature on categorical-predictor importance is scarce. The importance can be affected by the number of levels and the treatment of encoded columns. \cite{strobl2007bias} show that random-forest Gini importance can favor predictors with more categories. \cite{au2022grouped} examine grouped importance methods and demonstrate why indicator columns representing one categorical predictor should be permuted jointly. Treating these columns as one selection unit also connects categorical-variable selection to the group knockoff filter of \cite{dai2016group}, which controls group-level FDR in linear regression under its assumptions. For conditional-importance testing with mixed predictors, \cite{blesch2024conditional} combine conditional predictive impact with sequential knockoff sampling.

We develop PRISM (Persistent Regularized Integrated Sensitivity Measure), a prediction-based importance measure that assigns one score to each original predictor, including categorical predictors represented by multiple indicator columns. PRISM combines derivative or finite-difference sensitivities for continuous predictors with frequency-weighted variation in fitted predictions across categorical levels. In additive linear models with standardized continuous inputs, both scores quantify variation in a predictor’s fitted contribution on a common scale, and the categorical score is invariant to reference coding for an equivalent fitted function. For neural networks, PRISM averages prediction sensitivities along the regularized training path used by GRIP2, replacing its weight-based importance scores. The same scoring principle applies to fitted tree ensembles, implemented here with XGBoost. We evaluate both implementations for continuous, count, and categorical responses.

Section~\ref{sec:literature-0} reviews knockoff inference and related importance measures. Section~\ref{sec:methods-0} defines PRISM and describes its implementation and inferential assumptions. Section~\ref{sec:simulation-0} reports the simulation studies, with findings summarized in Section~\ref{sec:discussion-0}. Section~\ref{sec:conclusion-0} discusses the findings and future directions.

\section{Knockoff Inference and Related Work}
\label{sec:literature-0}

We review knockoff construction and importance scoring as distinct components of knockoff inference.

\paragraph*{Knockoffs for Gaussian Data}
For a known Gaussian predictor distribution, model-X knockoffs admit a closed-form construction. The original work in \citet{barber2015controlling,candes2018panning} introduces the concept of second-order knockoffs by requiring that the joint vectors \([X,\wt{X}]\) and their swapped versions \([X,\wt{X}]_{\text{swap}(S)}\) share the same first two moments. Specifically, the covariance matrix of the joint vector is defined as
\[
G = \begin{bmatrix}
        \Sigma & \Sigma - \text{diag}\{s\} \\
        \Sigma - \text{diag}\{s\} & \Sigma
    \end{bmatrix},
\]
where \(D = \text{diag}(s_1,\ldots,s_p)\) is computed by solving the convex optimization problem:
\[
    \text{minimize}\ \sum_{j}|1 - s_j|,\quad \text{subject to}\quad 
    \begin{cases}
        2\Sigma - D \succeq 0, \\
        s_j \geq 0, \quad 1\leq j\leq p.
    \end{cases}
\]
Given original predictors and their knockoffs, the procedure fits the response on the augmented inputs \([X,\wt{X}]\) and computes paired importance scores \(T_j\) and \(\wt{T}_j\) for original and knockoff predictors, respectively, for \(j\in\{1,\ldots,p\}\). Larger scores indicate greater importance. The knockoff statistic \(W\) must satisfy the swap property. For any set of swapped variables \(G\subseteq\{1,\ldots,p\}\):
\[
    W_j([\bX,\wt{\bX}]_{\text{swap}(G)},\by) =\begin{cases}
        -W_j([\bX,\wt{\bX}],\by) &\text{ if } j\in G\\
        W_j([\bX,\wt{\bX}],\by) &\text{ if } j\not\in G
    \end{cases}
\]
Together with valid model-X knockoffs, this sign-flip property supports FDR control by the knockoff+ filter.
A common choice is \(W_j = T_j - \wt{T}_j\). For a target FDR \(q\), the knockoff+ filter selects predictors with \(W_j \geq \tau\), where
\[
    \tau = \min\left\{ t > 0: \frac{1 + |\{ j: W_j \leq -t\}|}{\max(|\{j: W_j \geq t\}|,1)} \leq q\right\}.
\]
Early knockoff methods use ridge and LASSO coefficients as importance measures for linear models. \citet{he2022ghostknockoff} use z scores without generating explicit knockoff variables. Further results concern Gaussian predictors and linear models \citep{weinstein2017power,weinstein2020power}. For a categorical predictor represented by one-hot encoding (OHE), column-level scores must be aggregated into a predictor-level score.

\paragraph*{Mixed Predictors and Nonlinear Models}
\citet{sesia2019gene} consider categorical predictors. \citet{kormaksson2020sequential} use the Sequential Conditional Independent Pairs (SCIP) method, modeling continuous variables with linear functions and incorporating log-likelihoods for categorical variables, while \citet{blesch2024conditional} use SCIP to generate both continuous and categorical variables, linking categorical outcomes to quantiles of a latent normal distribution. \citet{khalil2024knockoff} uses SCIP to generate heterogeneous knockoffs and LASSO to compute importance scores. Group importances for categorical variables come from the \(\ell_2\) norm of each categorical variable's coefficients. \citet{wang2025knockoff} use XGBoost and Shapley importance scores for continuous and categorical predictors.

\citet{ge2025diffknock} use loss gradients and group parameter-based importance scores from neural networks with continuous predictors. \citet{zou2026grip2} develop GRIP2, which uses block stochastic regularization for group importance scoring in neural networks.

\section{Importance Measures and PRISM}
\label{sec:methods-0}

PRISM measures predictor importance through changes in fitted predictions. It combines local changes for continuous predictors with contrasts across the levels of categorical predictors and, for neural networks, averages these sensitivities along a regularized training path. Each original predictor receives one score, regardless of its number of encoded columns.

\subsection{Predictor-level Importance for Mixed Data}

Let $\bX$ contain $p$ predictors and let $\wt{\bX}$ denote their knockoff copies. We can use a flexible model (random forest, neural nets, penalized regressions, etc) to fit the response using the augmented inputs $[\bX,\wt{\bX}]$ and calculate paired scores $T_j$ and $\wt{T}_j$, yielding the knockoff statistic $W_j=T_j-\wt{T}_j$. Throughout, $p$ counts original predictors. A categorical predictor $X_j$ with $K_j$ levels remains one selection unit, even when represented by $K_j-1$ indicator columns. Its indicators and the corresponding knockoff indicators must therefore be scored and swapped as complete groups.

For a linear prediction function on standardized continuous inputs, the usual importance of a continuous predictor is the absolute fitted coefficient, $|\hat\beta_j|$. For a categorical predictor, a common choice is the norm of its nonreference coefficients, $\{\sum_{k=2}^{K_j}\hat\beta_{jk}^2\}^{1/2}$. This score depends on the reference coding: category effects $(0,1,2)$ give a norm of $\sqrt{5}$ with the first level as reference, whereas the equivalent effects $(-1,0,1)$ give $\sqrt{2}$ with the second level as reference.

We instead use the frequency-weighted standard deviation of the fitted category effects,
\begin{equation}
    T_j=\Big\{\sum_{k=1}^{K_j}\pi_{jk}\big(\hat\beta_{jk}-\bar\beta_j\big)^2\Big\}^{1/2},
    \qquad
    \bar\beta_j=\sum_{k=1}^{K_j}\pi_{jk}\hat\beta_{jk},
    \label{eq:categorical-weighted-sd}
\end{equation}
including the reference coefficient $\hat\beta_{j1}=0$, where $\pi_{jk}$ is the relative frequency of level $k$. Changing the reference level shifts all category effects by a common constant, which leaves $T_j$ unchanged for an equivalent fitted function; with equal frequencies, both representations above give $\sqrt{2/3}$. This invariance concerns the score: refitting a penalized model under another coding may change the fitted function itself. The score is the standard deviation of the predictor's fitted contribution over the distribution of $X_j$. For a standardized continuous predictor, $|\hat\beta_j|$ is the same quantity. This gives the continuous and categorical scores a common interpretation in the additive linear setting. For a binary predictor, $T_j=|\hat\beta_{j2}|\{\pi_{j2}(1-\pi_{j2})\}^{1/2}$, the coefficient of its standardized indicator. The coefficient range $\max_k\hat\beta_{jk}-\min_k\hat\beta_{jk}$ is also reference-invariant, but it measures a contrast across the whole support of $X_j$ rather than a variation per standard deviation. This difference in scale can affect comparisons between continuous and categorical importance scores under a common threshold. Frequency weighting gives less weight to rarely observed levels. We compute $\pi_{jk}$ as the frequency of level $k$ pooled over the $2n$ values of $X_j$ and $\wt{X}_j$, giving the predictor and its knockoff identical weights.

\subsection{PRISM Sensitivity Scores}
\label{sec:prism-0}

Let $\bz_i$ denote the encoded augmented input for observation $i$, and let $g_b$ be a scalar prediction function evaluated after training block $b$, for $b=1,\ldots,B$. For a single fitted model, take $B=1$. Given a nonnegative sensitivity $S_{ijb}$, PRISM first averages over observations and then over training blocks:
\begin{equation}
    T_{jb}=\frac{1}{n}\sum_{i=1}^n S_{ijb},
    \qquad
    T_j=\frac{1}{B}\sum_{b=1}^B T_{jb},
    \qquad
    W_j=T_j-\wt{T}_j.
    \label{eq:prism-aggregation}
\end{equation}
The knockoff score $\wt{T}_j$ is obtained by applying the same operations to the corresponding knockoff input. The sample average integrates sensitivity over the empirical predictor distribution; the block average records its persistence across regularization settings.

\paragraph*{Continuous predictors.}
Continuous inputs are standardized, and sensitivities are taken with respect to the standardized predictor, so that every continuous score is a change in prediction per standard deviation of $X_j$. For a differentiable model, set $S_{ijb}=|\partial g_b(\bz_i)/\partial X_{ij}|$. Taking the absolute value before averaging prevents positive and negative local effects from canceling. In a linear model on standardized inputs, this score reduces to $|\hat\beta_j|$. When derivatives are unavailable, use the central finite-difference sensitivity
\begin{equation}
    S_{ijb}(h)=\left|
    \frac{g_b(\bz_i+h e_j)-g_b(\bz_i-h e_j)}{2h}
    \right|,
    \qquad h>0,
    \label{eq:prism-finite-difference}
\end{equation}
where $e_j$ selects the standardized coordinate corresponding to $X_j$. For smooth prediction functions, this approximates the absolute derivative. For tree ensembles, whose predictions are piecewise constant, it measures prediction changes over a finite interval. We use finite-difference scoring with $h=1$, a step of one standard deviation in each direction, for both neural networks and tree ensembles; the same preprocessing and bandwidth are applied to original and knockoff variables.

\paragraph*{Categorical predictors.}
A derivative with respect to a category label has no intrinsic meaning. Instead, let $\bz_i^{j\leftarrow k}$ be the augmented input obtained by setting predictor $j$ to level $k$, with all other original and knockoff predictors held fixed. When indicators are used, this operation replaces the entire indicator block with the valid encoding of level $k$, including the all-zero block for the reference level. With $\pi_{jk}$ the pooled level frequencies of Section~\ref{sec:methods-0}, define
\begin{equation}
    S_{ijb}=\Big\{\sum_{k=1}^{K_j}\pi_{jk}\big(g_b(\bz_i^{j\leftarrow k})-\bar g_{ijb}\big)^2\Big\}^{1/2},
    \qquad
    \bar g_{ijb}=\sum_{k=1}^{K_j}\pi_{jk}\,g_b(\bz_i^{j\leftarrow k}).
    \label{eq:prism-categorical-weighted-sd}
\end{equation}
Categorical importance averages the frequency-weighted standard deviations of fitted predictions across levels, computed for each observation. Every category, including the reference category, has its own fitted prediction, so no additional zero is needed. In an additive linear model, this definition recovers the coefficient score \eqref{eq:categorical-weighted-sd}, and the continuous score recovers $|\hat\beta_j|$, so both remain on the scale of a predictor's fitted contribution. In a nonlinear model, the categorical contrasts can vary with the remaining inputs. It is invariant to relabeling categories when the fitted prediction function is preserved, and the pooled weights are unchanged when $X_j$ and $\wt{X}_j$ are swapped. For neural networks, $\bz_i^{j\leftarrow k}$ sets the whole (standardized) indicator block to the encoding of level $k$; tree ensembles with native categorical splits set the predictor to level $k$ directly. Level frequencies enter only through $\pi_{jk}$; the indicator encoding does not rescale the score.

\subsection{Count and Categorical Responses}

The prediction scale determines the interpretation of sensitivity. For a continuous response, $g_b$ represents the fitted conditional mean. The same scalar construction applies to other responses after an appropriate transformation of the fitted prediction.

\paragraph*{Count responses.}
Let $\hat\mu_b(\bz)>0$ be the fitted conditional mean and set $g_b(\bz)=\log\hat\mu_b(\bz)$. PRISM then measures changes on the log-mean scale. For continuous predictors, the local score is $|\partial\log\hat\mu_b(\bz_i)/\partial X_{ij}|$, or its finite-difference counterpart; for categorical predictors, it is the frequency-weighted standard deviation of fitted log means across levels. Zero observed counts are permitted because the logarithm is applied to the positive fitted mean.

\paragraph*{Categorical responses.}
For a response with $K_y$ categories, let $\hat\pi_{bk}(\bz)>0$ denote its fitted category probabilities. Use the $(K_y-1)$-dimensional vector of reference-category log odds, $g_b(\bz)=(\log\{\hat\pi_{bk}(\bz)/\hat\pi_{b1}(\bz)\})_{k=2}^{K_y}$. This represents the fitted response distribution through nonredundant contrasts. Let $\widehat\Sigma_b$ be the sample covariance of the fitted vectors $g_b(\bz_i)$ and set
\begin{equation}
    \Omega_b=\left(\widehat\Sigma_b+\varepsilon_b I\right)^{-1},
    \qquad
    \varepsilon_b=\max\left\{10^{-6}\operatorname{tr}(\widehat\Sigma_b)/(K_y-1),\,10^{-12}\right\},
    \label{eq:prism-omega}
\end{equation}
where $\varepsilon_b I$ stabilizes inversion when the covariance estimate is singular or poorly conditioned. Write $\|v\|_{\Omega_b}=(v^{\mathsf T}\Omega_b v)^{1/2}$. For a continuous predictor, let $\delta_{ijb}=\partial g_b(\bz_i)/\partial X_{ij}$, or its vector central difference as in \eqref{eq:prism-finite-difference}, and set $S_{ijb}=\|\delta_{ijb}\|_{\Omega_b}$. For a categorical predictor, set
\begin{equation}
    S_{ijb}=\Big\{\sum_{k=1}^{K_j}\pi_{jk}
    \big\|g_b(\bz_i^{j\leftarrow k})-\bar g_{ijb}\big\|_{\Omega_b}^2\Big\}^{1/2},
    \qquad
    \bar g_{ijb}=\sum_{k=1}^{K_j}\pi_{jk}\,g_b(\bz_i^{j\leftarrow k}),
    \label{eq:prism-multiclass-categorical}
\end{equation}
the frequency-weighted $\Omega_b$-standard deviation of the fitted contrast vectors across levels. The score is then aggregated exactly as in \eqref{eq:prism-aggregation},
\begin{equation}
    T_{jb}=\frac{1}{n}\sum_{i=1}^n S_{ijb},
    \qquad
    T_j=\frac{1}{B}\sum_{b=1}^B T_{jb},
    \label{eq:prism-multiclass}
\end{equation}
giving the mean local Mahalanobis sensitivity over observations
and training blocks. Within each block, the same $\Omega_b$
is used for original and knockoff predictors. When $K_y=2$,
the construction uses scalar log-odds sensitivities multiplied
by $\sqrt{\Omega_b}$, a scaling factor common to all predictors
within block $b$.

\subsection{Model Fitting and Regularization}

\paragraph*{Neural networks.}
NN PRISM uses the block stochastic regularization scheme of \citet{zou2026grip2}. Let $w_r$ collect the first-layer weights associated with predictor group $r$ in the augmented input, including all indicator columns for a categorical predictor, and let $\theta_{\mathrm{deep}}$ contain the remaining parameters. For fixed $(\lambda,a)$, training minimizes
\begin{equation}
    \frac{1}{n}\sum_{i=1}^n\ell\{y_i,f_\theta(\bz_i)\}
    +\lambda\sum_{r=1}^{2p}\left(|r|^{-1}\|w_r\|_2^2+\epsilon\right)^{a/2}
    +\frac{\gamma}{2}\|\theta_{\mathrm{deep}}\|_2^2,
    \label{eq:prism-training}
\end{equation}
where the response-specific loss is listed in Section~\ref{sec:data-generation-0}. Here $|r|$ is the number of input columns in group $r$ (one for a continuous predictor, $K_j-1$ for a categorical one), and $\epsilon=10^{-8}$ smooths the penalty at zero for $a<1$. Up to $\epsilon$, each group is penalized through its root-mean-square column norm $\|w_r\|_2/|r|^{1/2}$, so a categorical group and a continuous predictor receive the same penalty at equal per-column weight magnitude; for continuous predictors the term is $\|w_r\|_2^a$. We use $\gamma=10^{-4}$. Training begins with an unregularized warm-up. At the start of each of $B$ blocks, draw $(\log\lambda_b,a_b)$ uniformly from $[\log\lambda_{\min},\log\lambda_{\max}]\times[a_{\min},1]$ with $a_{\min}=0.3$, perform $M$ full-batch Adam updates with the optimizer state reset at the block start, and record the PRISM scores of the resulting model. Training continues from the preceding block's weights, so these fitted models form a dependent sequence. The final score averages their sensitivities as in \eqref{eq:prism-aggregation} or \eqref{eq:prism-multiclass}. The interval $[\lambda_{\min},\lambda_{\max}]$ is calibrated after warm-up by the gradient-ratio rule of \citet{zou2026grip2}, with target ratios $[0.01,1]$; network architecture and other tuning parameters are specified separately.

The GRIP2 comparison uses the same fitted networks but records first-layer weight norms instead of prediction sensitivities. Its block score is the root-mean-square column norm $\|w_{jb}\|_2/|r_j|^{1/2}$ of the predictor's first-layer weights, which is $\|w_{jb}\|_2$ for a continuous predictor and $\|w_{jb}\|_2/(K_j-1)^{1/2}$ for a categorical one. The penalty in \eqref{eq:prism-training} uses the same group statistic. Averaging these scores across blocks isolates the choice of importance measure from the training procedure. NN PRISM scores predictions on the response scales defined above, using derivatives or finite differences for continuous predictors and prediction contrasts for categorical predictors. Algorithm~\ref{alg:local-grad-0} summarizes the scalar-response procedure.

\paragraph*{Tree ensembles and implementation.}
PRISM also applies to tree ensembles through the central differences in \eqref{eq:prism-finite-difference} for continuous predictors, with the same standardized step $h=1$, and the frequency-weighted standard deviations \eqref{eq:prism-categorical-weighted-sd} (or \eqref{eq:prism-multiclass-categorical}, for a categorical response) for categorical predictors. XGB PRISM uses this construction with a fitted XGBoost model and $B=1$. The comparisons include random-forest impurity importance, labeled ``RF Gini'' in the figures, which summarizes improvements at tree splits. The Python package \verb|heteroknockoffpy| \citep{heteroknockoffpy2026} implements the methods; simulation settings and model hyperparameters are reported in Section~\ref{sec:simulation-0} and Table~\ref{tab:parameters-comparison-0}.

\subsection{Knockoff Construction and Validity}
\label{sec:heterogeneous-0}

The importance construction is distinct from the generation of knockoff variables. For the comparisons in Section~\ref{sec:simulation-0}, we use a common second-order construction on the observed continuous predictors and the $K_j-1$ indicators for each categorical predictor. Denote the generated knockoff indicator values by $\wt Z_{ijk}$, for $k=2,\ldots,K_j$. We reconstruct the reference value as $\wt Z_{ij1}=1-\sum_{k=2}^{K_j}\wt Z_{ijk}$ and assign the knockoff category by $\wt X_{ij}=\arg\max_{1\leq k\leq K_j}\wt Z_{ijk}$. The latent predictor distribution used to generate the simulation data is described in Section~\ref{sec:data-generation-0}.

For knockoff inference, swapping any original predictor with its knockoff must exchange their importance scores and leave other scores unchanged. For categorical predictors, the swap acts on the entire indicator group. If preprocessing, tuning, fitting, and score evaluation satisfy this equivariance, then $W_j=T_j-\wt T_j$ changes sign exactly when group $j$ is swapped. Random initialization and other stochastic fitting operations must also respect the swap symmetry; symmetry of the model architecture alone does not establish this property for a fitted procedure.

Under this scoring condition, invariance of the joint predictor--knockoff distribution under swapping any subset of predictor pairs, and conditional independence of the knockoffs and response given the original predictors, the knockoff+ threshold controls FDR \citep{candes2018panning}. Matching the first two moments of encoded predictors and then assigning categories does not by itself establish this distributional invariance. We therefore evaluate the encoded-and-decoded construction empirically. A Gaussian latent simulation model alone does not establish exact FDR control for this construction.

\section{Numerical Studies}
\label{sec:simulation-0}

We evaluate variable selection with mixed continuous and categorical predictors under continuous, count, and categorical response models. The studies examine empirical FDR and power as signal strength, predictor dependence, and sample size vary. The simulation datasets are archived on Zenodo \citep{prismsim2026} and can be
downloaded and loaded with \verb|heteroknockoffpy|'s optional
\verb|example-data| extra \citep{heteroknockoffpy2026}.

\subsection{Simulation Design}
\label{sec:data-generation-0}

Each dataset contains $p=30$ predictors: 20 continuous variables and 10 categorical variables with four levels each. We generate independent latent vectors $\bU_i\sim N_L(0,\Sigma)$, where $L=p_{\mathrm{con}}+\sum_{j=p_{\mathrm{con}}+1}^{p}(K_j-1)=50$ and $\Sigma_{ab}=\rho^{|a-b|}$. After applying a common random permutation of the latent coordinates across observations, we assign one coordinate to each continuous predictor and $K_j-1$ coordinates to the log weights of each categorical predictor. Setting the reference log weight to $U_{ij1}=0$, we sample category $k$ with probability $\Pr(X_{ij}=k\mid\bU_i)=\exp(U_{ijk})/\sum_{\ell=1}^{K_j}\exp(U_{ij\ell})$. This construction induces dependence among predictors of both types. All methods use the knockoff construction described in Section~\ref{sec:heterogeneous-0}.

For categorical predictors, define $V_{ij}=v(X_{ij})$, with $(v(1),v(2),v(3),v(4))=(-1.34,-0.45,0.45,1.34)$. This mapping enters the response-generating models but is not supplied to the fitted models. The active set is $\mathcal S=\{2,7,13,18,23,27\}$, comprising four continuous and two categorical predictors.

We compare NN PRISM, GRIP2, XGB PRISM, and RF impurity importance. NN PRISM and GRIP2 use the same fitted networks and training paths, so their comparison isolates the importance score. The linear scenario additionally evaluates LASSO with the frequency-weighted categorical score \eqref{eq:categorical-weighted-sd}. We vary effect magnitude $d$, latent correlation $\rho$, or sample size $n$, one at a time, holding the remaining parameters at their baseline values. Table~\ref{tab:parameters-comparison-0} reports the baselines and tuning parameters for the interaction-based continuous, count, and categorical scenarios; the linear baseline is given in Figure~\ref{fig:linear-outcome-0}.

All methods select variables with the knockoff+ threshold at nominal level $q=0.2$. For a selected set $\widehat{\mathcal S}$, the false discovery proportion is $|\widehat{\mathcal S}\setminus\mathcal S|/(|\widehat{\mathcal S}|\vee1)$ and power is $|\widehat{\mathcal S}\cap\mathcal S|/|\mathcal S|$. Empirical FDR and power average these quantities over 50 independent replicates at each setting; each replicate draws new predictors, knockoffs, and responses, and every method is applied to the same replicate data. Error bars show $\pm1$ standard error of the mean over replicates. We also report both metrics after restricting the selected and active sets to categorical predictors. These subgroup summaries assess performance on categorical variables separately; overall FDR control does not imply control within this subgroup. The dotted lines in the FDR panels mark the nominal level $0.2$.

Hyperparameters for XGB PRISM and for the networks shared by NN PRISM and GRIP2 were tuned once per response type, at the baseline setting, on independently generated data, by random search over 30 candidates scored by 3-fold cross-validated predictive loss on $[\bX,\wt{\bX}]$: squared error for continuous responses, Poisson deviance for counts, and log loss for categorical responses. The three best candidates were revalidated and the best was fixed for every setting; tuning did not use selection outcomes. RF impurity importance uses fixed hyperparameters. Networks have one hidden layer; the tuned values are listed in Table~\ref{tab:parameters-comparison-0}.

\subsection{Continuous Responses}
\label{sec:continuous-outcome-0}

We consider two regression scenarios with $Y_i=d\,f(\bX_i)+\epsilon_i$, where $\epsilon_i\stackrel{\mathrm{iid}}{\sim}N(0,1)$ independently of the predictors. The signal functions are
\begin{equation}
\begin{aligned}
    f_{\mathrm L}(\bX_i)
        &= X_{i2}-X_{i7}+X_{i13}-X_{i18}+V_{i23}-V_{i27},\\
    f_{\mathrm I}(\bX_i)
        &= 0.99X_{i2}X_{i7}+X_{i13}V_{i23}+X_{i18}V_{i27}.
\end{aligned}
\label{eq:simulation-signals}
\end{equation}
The first scenario has linear additive effects; the second places every active predictor in a pairwise interaction. Both use the same active set and noise distribution.

\begin{figure}[p!]
    \centering
    \caption{LASSO with frequency-weighted categorical importance under linear additive effects. Rows vary effect magnitude $d$, latent correlation $\rho$, and sample size $n$; columns show overall power, overall FDR, categorical-predictor power, and categorical-predictor FDR. Baseline: $d=4.5$, $\rho=0.6$, and $n=1024$. Results average 50 replicates; error bars show $\pm1$ Monte Carlo standard error; the nominal overall FDR is $0.2$.}
    \label{fig:linear-outcome-0}
    \includegraphics[]{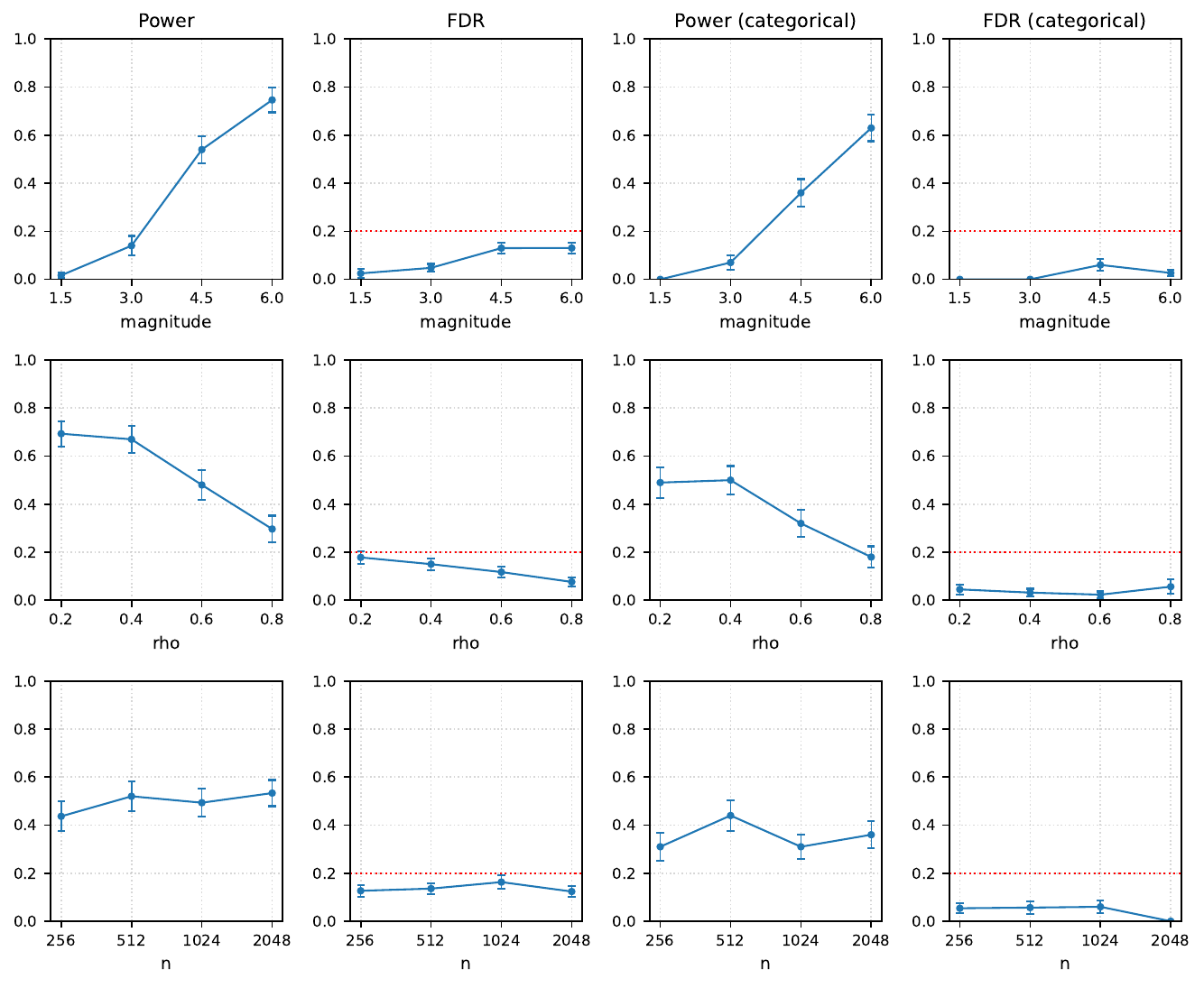}
\end{figure}

\paragraph*{Scenario 1: Linear additive effects.}
With $f=f_{\mathrm L}$, we evaluate LASSO using the frequency-weighted categorical score \eqref{eq:categorical-weighted-sd}. Figure~\ref{fig:linear-outcome-0} shows power increasing with effect magnitude and decreasing with stronger predictor dependence, while it changes little over the sample sizes considered. Categorical predictors follow the same qualitative trends, although their power is generally lower than overall power. The empirical FDR estimates remain below the plotted reference level across the settings shown, both overall and within the categorical subset.

\begin{figure}[p!]
    \centering
    \caption{Importance-score comparisons for continuous responses with pairwise interactions. Rows vary $d$, $\rho$, and $n$; columns show overall power, overall FDR, categorical-predictor power, and categorical-predictor FDR. Baseline: $d=16$, $\rho=0.6$, and $n=1024$. Results average 50 replicates; error bars show $\pm1$ Monte Carlo standard error; the nominal overall FDR is $0.2$.}
    \label{fig:continuous-importances-0}
    \includegraphics[]{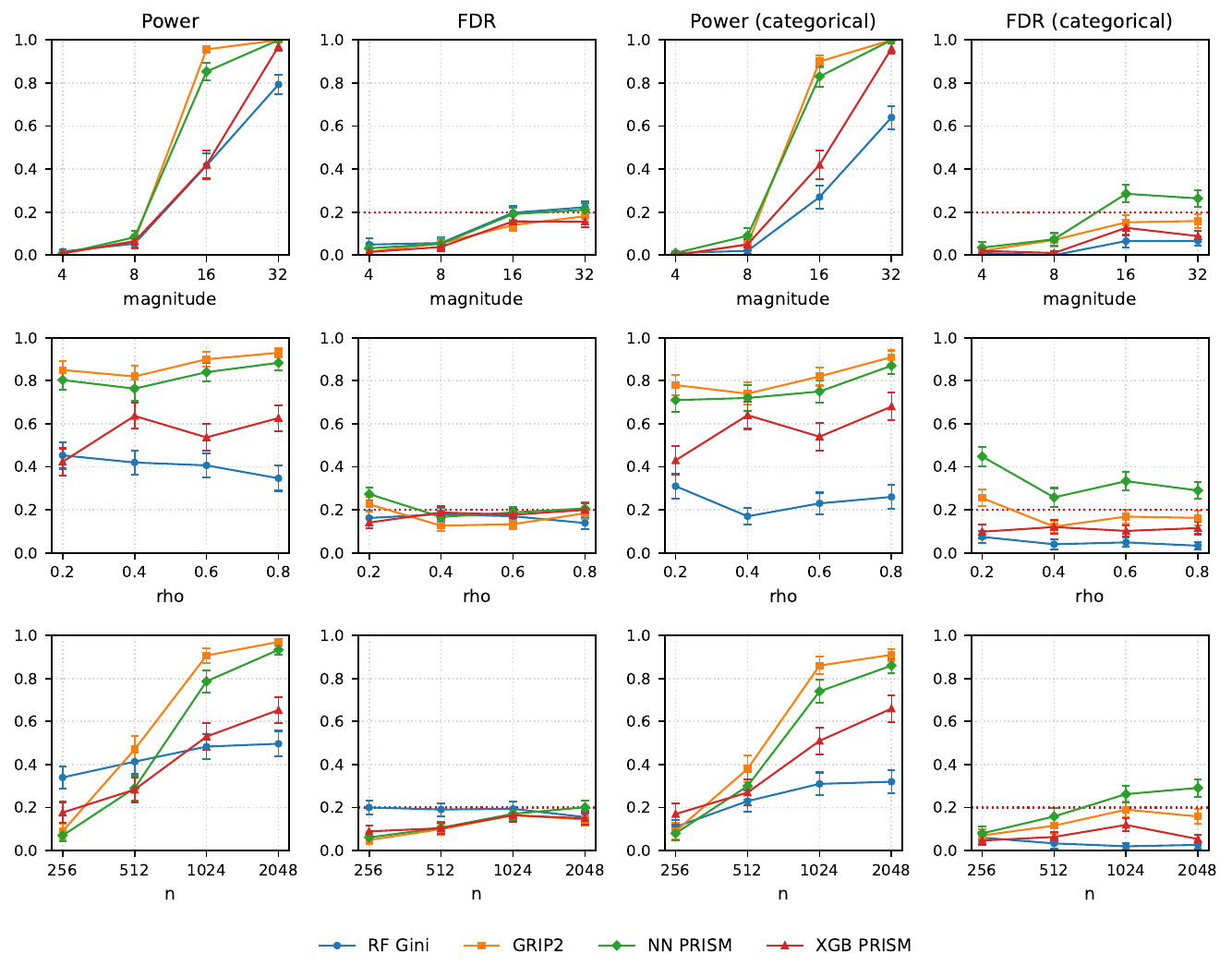}
\end{figure}

\paragraph*{Scenario 2: Pairwise interactions.}
With $f=f_{\mathrm I}$, selection requires capturing interactions between continuous predictors and between continuous and categorical predictors. In Figure~\ref{fig:continuous-importances-0}, NN PRISM and GRIP2 have similar estimated power, exceeding that of the tree-based scores at moderate to large effect magnitudes, across the correlations considered, and for $n\ge 1024$; XGB PRISM generally has higher power than RF impurity importance. At the weakest signals all methods have little power, and at the smallest sample size the tree-based scores have slightly higher power. Overall FDR estimates are near or below the reference level except for NN PRISM under the weakest latent correlation. Within the categorical subset, however, NN PRISM's FDR estimates exceed the reference level once its power is substantial, whereas GRIP2 and the tree-based scores remain closer to or below it.

\begin{figure}[p!]
    \centering
    \caption{Automatic differentiation and finite-difference scoring for NN PRISM under the continuous interaction scenario. Rows vary $d$, $\rho$, and $n$; columns show overall power, overall FDR, categorical-predictor power, and categorical-predictor FDR. Baseline: $d=16$, $\rho=0.6$, and $n=1024$. Results average 50 replicates; error bars show $\pm1$ Monte Carlo standard error; the nominal overall FDR is $0.2$.}
    \label{fig:continuous_local_grad_0}
    \includegraphics[]{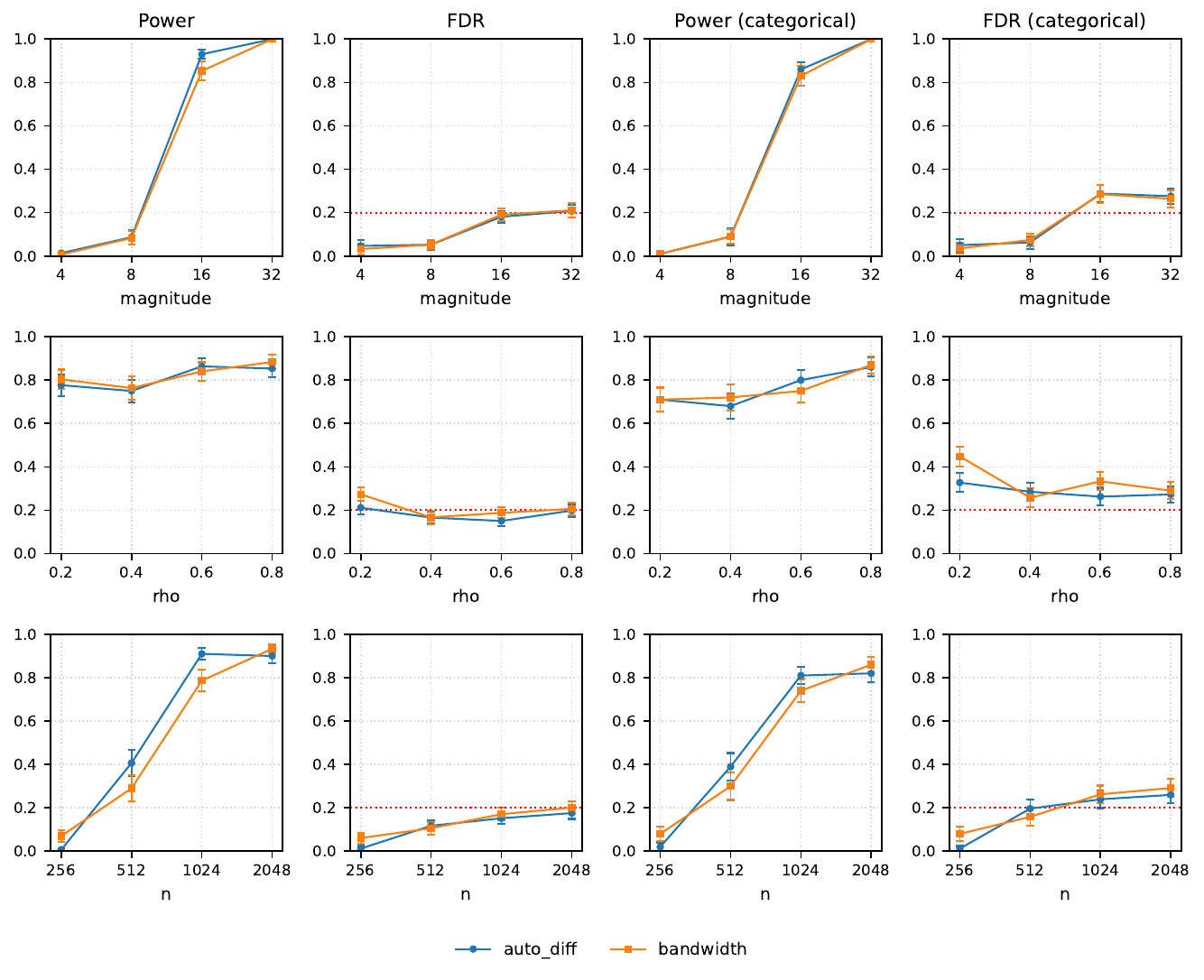}
\end{figure}

\paragraph*{Derivative scoring and finite differences.}
Figure~\ref{fig:continuous_local_grad_0} compares derivative scoring by automatic differentiation with finite-difference scoring for NN PRISM under the interaction scenario. Their power estimates are similar, while FDR estimates differ across settings. Finite differences are used in the main PRISM comparisons and apply to both neural networks and tree ensembles.

\subsection{Count and Categorical Responses}

We generate $Y_i\mid\bX_i\sim\operatorname{Poisson}(\mu_i)$ with $\log\mu_i=d\,f_{\mathrm I}(\bX_i)$, using the interaction signal in \eqref{eq:simulation-signals}. PRISM evaluates sensitivity on the fitted log-mean scale. The baseline is $d=12$, $\rho=0.6$, and $n=4096$.

\begin{figure}[p!]
    \centering
    \caption{Importance-score comparisons for Poisson responses with an interaction-based log mean. Rows vary $d$, $\rho$, and $n$; columns show overall power, overall FDR, categorical-predictor power, and categorical-predictor FDR. Baseline: $d=12$, $\rho=0.6$, and $n=4096$. Results average 50 replicates; error bars show $\pm1$ Monte Carlo standard error; the nominal overall FDR is $0.2$.}
    \label{fig:count-importances-0}
    \includegraphics[]{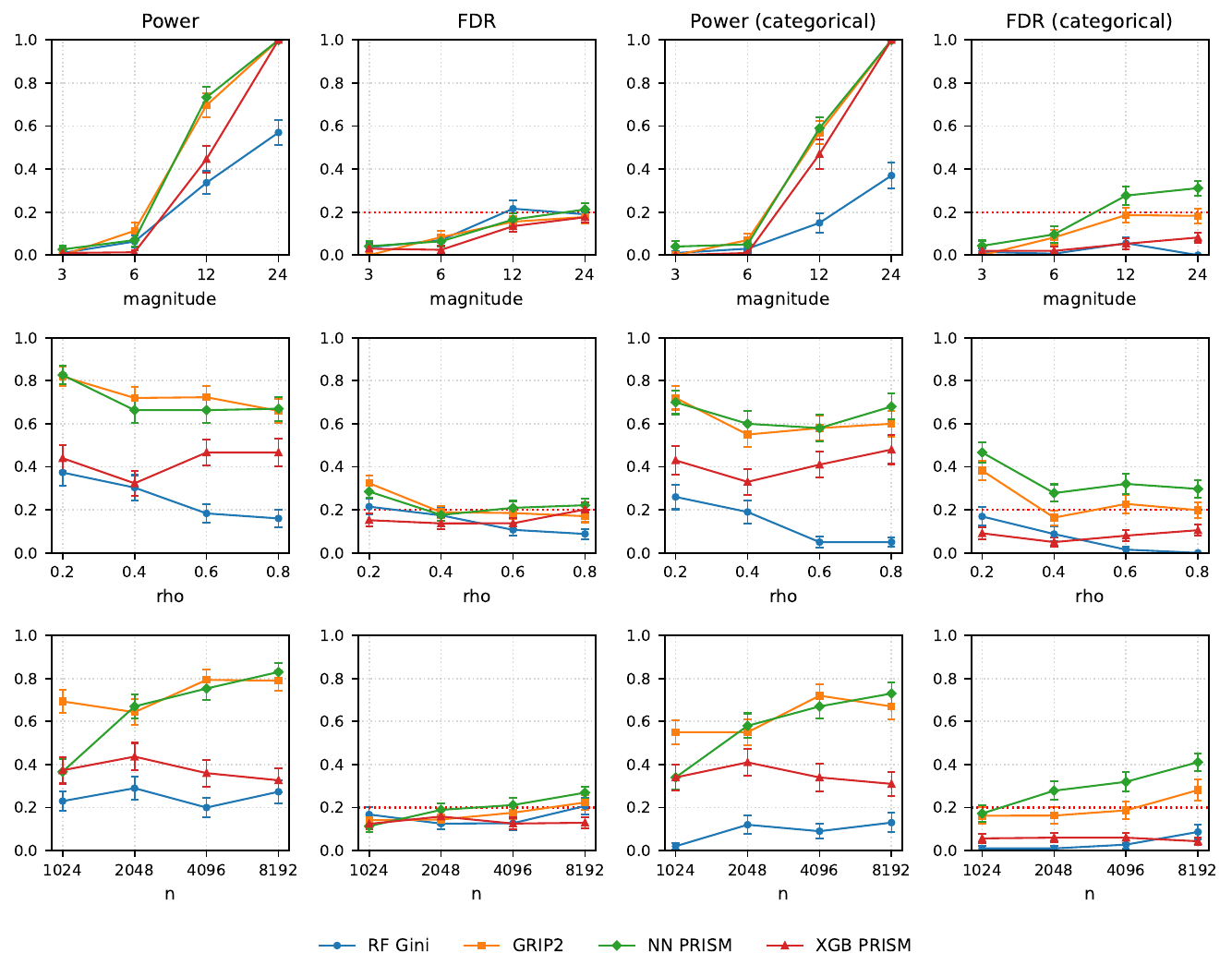}
\end{figure}

In Figure~\ref{fig:count-importances-0}, NN PRISM and GRIP2 generally attain the highest power. Their power estimates are usually comparable, although NN PRISM has lower power than GRIP2 in some settings, particularly at the smallest sample size. As in the continuous interaction scenario, FDR exceeds the reference level in some settings, with more pronounced departures for categorical predictors.

For a three-category response, define the log weights
\begin{equation}
\begin{aligned}
    h_{i1} &= d\,f_{\mathrm I}(\bX_i),\\
    h_{i2} &= d(0.99X_{i2}X_{i18}+X_{i7}V_{i27}),\\
    h_{i3} &= d(0.99X_{i7}X_{i13}+X_{i18}V_{i23}).
\end{aligned}
\label{eq:simulation-categorical}
\end{equation}
We sample $Y_i$ according to $\Pr(Y_i=k\mid\bX_i)=\exp(h_{ik})/\sum_{\ell=1}^{3}\exp(h_{i\ell})$. PRISM measures sensitivity through two fitted log-odds contrasts relative to category 1, as described in Section~\ref{sec:methods-0}.

\begin{figure}[p!]
    \centering
    \caption{Importance-score comparisons for three-category responses. Rows vary $d$, $\rho$, and $n$; columns show overall power, overall FDR, categorical-predictor power, and categorical-predictor FDR. Baseline: $d=24$, $\rho=0.6$, and $n=4096$. Results average 50 replicates; error bars show $\pm1$ Monte Carlo standard error; the nominal overall FDR is $0.2$.}
    \label{fig:categorical-importances-0}
    \includegraphics[]{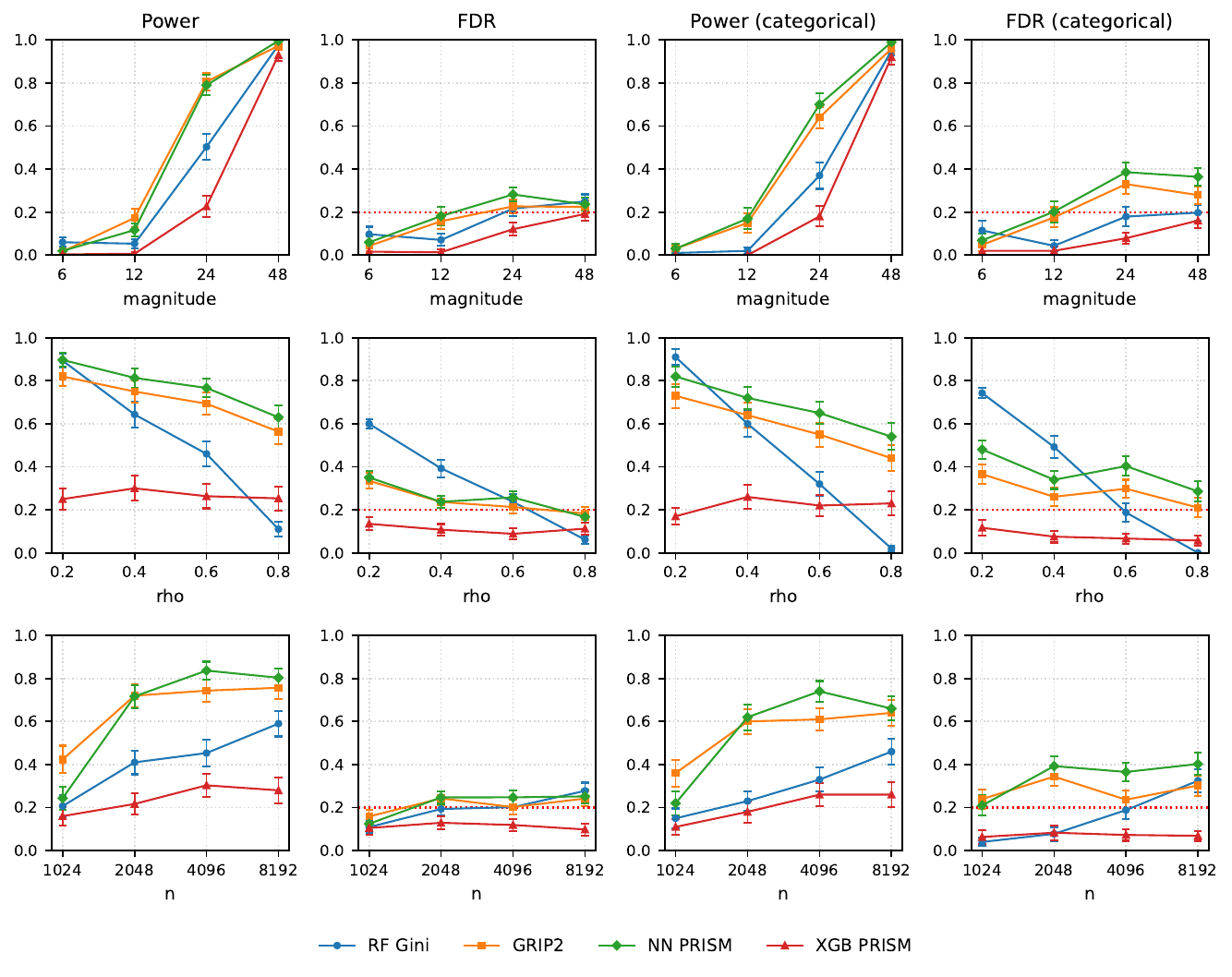}
\end{figure}

In Figure~\ref{fig:categorical-importances-0}, the neural-network scores have the highest power at the baseline effect magnitude and across most correlations and sample sizes. All methods approach unit power at the largest effect magnitude. Stronger predictor dependence reduces power. The neural-network scores also exhibit FDR above the reference level in many settings, particularly within the categorical-predictor subset. RF impurity importance attains high power under weak correlation, with FDR estimates above 0.2. XGB PRISM has relatively low power and FDR estimates below the reference level throughout.

\subsection{Summary of Numerical Findings}
\label{sec:discussion-0}

To summarize, the simulations used 20 continuous and 10 four-level categorical predictors. Under linear additive effects, LASSO with the frequency-weighted categorical score kept empirical FDR below the nominal level $0.2$, both overall and within the categorical subset. Under pairwise interactions, NN PRISM attained power similar to that of GRIP2 computed from the same networks, and both generally exceeded the tree-based scores at moderate to large signals; NN PRISM had lower power than GRIP2 at the smallest sample size for count responses. Derivative and finite-difference scoring gave similar power. XGB PRISM generally had higher power than RF impurity importance for continuous responses, and its FDR estimates remained below $0.2$ in the count and categorical scenarios, at lower power than the network-based scores. The main weakness was FDR within the categorical subset. For NN PRISM, these estimates exceeded $0.2$ once power was substantial and reached about $0.45$ at $\rho=0.2$ in each interaction scenario. GRIP2, using the same knockoffs and fitted networks, stayed near $0.2$ for continuous responses but also exceeded it for count and categorical responses. The prediction-based score therefore appears to amplify, but not solely cause, this inflation. Overall, the results support PRISM as one scoring rule across predictor types, prediction models, and response types. They do not show a uniform power advantage over existing scores, and each power comparison should be read with the corresponding FDR estimate.

\section{Conclusions and Discussion}
\label{sec:conclusion-0}

We proposed PRISM, a prediction-based importance measure that assigns one knockoff score to each original predictor when continuous and categorical predictors are mixed. Continuous predictors are scored by absolute derivatives or central finite differences of the fitted prediction with respect to the standardized predictor. Categorical predictors are scored by the frequency-weighted standard deviation of fitted predictions across all levels, with level frequencies pooled over the predictor and its knockoff. The same construction applies to count responses on the fitted log-mean scale and to categorical responses through covariance-weighted log-odds contrasts. In additive linear models, both scores equal the standard deviation of a predictor's fitted contribution, so continuous and categorical predictors are compared on a common scale under one knockoff threshold, and the categorical score does not depend on the reference category for an equivalent fitted function. For neural networks, PRISM averages sensitivities along the block stochastic regularization path of GRIP2; for tree ensembles, finite differences provide sensitivities where derivatives are uninformative.

Several directions can follow the current work. First, the categorical-subset FDR inflation should be diagnosed by pairing PRISM with knockoff generators designed for categorical predictors, such as sequential conditional constructions \citep{kormaksson2020sequential,blesch2024conditional}, and by checking the empirical swap symmetry of the fitted scores. Second,  the covariance-weighted construction for categorical responses suggests an extension to multiple responses of different types, which would require a common scale across response components. Finally, dependent observations, such as time series or panel data, require knockoff constructions and scoring rules that account for the dependence.

\section{Disclosures and Transparency}

\subsection{Data Availability} The simulation datasets in Section~\ref{sec:simulation-0} are available for download from Zenodo and can be accessed with the \verb|example-data| extra of the Python package \verb|heteroknockoffpy|.

\subsection{Declaration of Interest} The authors declare no financial interests relevant to this research.

\subsection{Declaration of Generative AI Use} 
The authors used generative AI for the following purposes:
\begin{itemize}
    \item Identifying spelling, grammatical, and typographical errors;
    \item Assist in creating and formatting tables and figures from completed data;
    \item Assist in coding and implementing the method.
\end{itemize}

\bibliography{citations}

\newpage
\appendix
\begin{algorithm}
    \caption{Neural Network PRISM with Frequency-Weighted Categorical Scores for a Scalar Response}
    \label{alg:local-grad-0}
    \begin{algorithmic}[1]
        \INPUT Data \(\left([\bX, \wt{\bX}],\by \right)\)
        \REQUIRE Parameters \(B\) training blocks, \(M\) full-batch updates per block, bandwidth \(h > 0\) on standardized predictors, \(a_{\min} = 0.3\)
        \REQUIRE Calibrated parameters \(\lambda_{\min},\lambda_{\max}\)
        \REQUIRE Warmed-up initial model \(\hat{g}_1: [\bX,\wt{\bX}]_i \mapsto \hat{\by}_i\) (unregularized warm-up)
        \REQUIRE Training iteration method \(H: \lambda, a, [\bX, \wt{\bX}], \by, \hat{g}_{t} \mapsto \hat{g}_{t+1}\)
        \OUTPUT Knockoff statistics \(W_j\) for \(j = 1, \ldots, p\)
        \FOR{\(b = 1,\ldots, B\)}
            \STATE Generate \(\log\lambda_b, a_b \sim \mathcal{U} ( [\log \lambda_{\min},\log \lambda_{\max}] \times [a_{\min},1] )\)
            \FOR{\(m = 1,\ldots,M\)}
                \STATE Train \(\hat{g}_{(b-1)M + m + 1} = H(\lambda_b, a_b, [\bX, \wt{\bX}], \by, \hat{g}_{(b-1)M + m})\)
            \ENDFOR % {\(m = 1,\ldots,M\)}
            \STATE Let \(\hat{g}^*_b := \hat{g}_{bM + 1}\)
            \FOR{\(j = 1,\ldots, p\)}
                \IF{\(\bX_{\cdot j}\) is numeric}
                    \IF{exact derivative \(\partial \hat{g}^*_b / \partial \bX_{ij}\) available}
                        \STATE \(T_{ijb} = \left| \frac{\partial \hat{g}^*_b([\bX,\wt{\bX}]_i)}{\partial \bX_{ij}} \right|; \wt{T}_{ijb} = \left| \frac{\partial \hat{g}^*_b([\bX,\wt{\bX}]_i)}{\partial \wt{\bX}_{ij}} \right|\)
                    \ELSE
                        \STATE \(T_{ijb} = \left| \frac{\hat{g}^*_b([\bX,\wt{\bX}]_i + h e_j) - \hat{g}^*_b([\bX,\wt{\bX}]_i - h e_j)}{2h} \right|; \wt{T}_{ijb} = \left| \frac{\hat{g}^*_b([\bX,\wt{\bX}]_i + h \tilde{e}_j) - \hat{g}^*_b([\bX,\wt{\bX}]_i - h\tilde{e}_j) }{2h} \right|\) 
                    \ENDIF
                \ELSIF{\(\bX_{\cdot j}\) is categorical with levels \(1,\ldots,K_j\)}
                    \STATE \COMMENT{Setting \(X_j = k\) replaces the whole indicator block of \(X_j\) (or \(\wt{X}_j\)) with the encoding of level \(k\)}
                    \STATE Let \(\mathcal{G}_{ijb} := \left\{ \hat{g}^*_b([\bX_{-j}, \bX_{j} = k,\wt{\bX}]_i) : k = 1, \ldots, K_j \right\}\)
                    \STATE Let \(\wt{\mathcal{G}}_{ijb} := \left\{ \hat{g}^*_b([\bX,\wt{\bX}_{ -j}, \wt{\bX}_{j} = k]_i) : k = 1, \ldots, K_j \right\}\)
                    \STATE \COMMENT{\(\pi_{jk}\): frequency of level \(k\) pooled over \(\bX_{\cdot j}\) and \(\wt{\bX}_{\cdot j}\); \(\operatorname{sd}_{\pi}\) is the \(\pi\)-weighted standard deviation over levels}
                    \STATE \(T_{ijb} = \operatorname{sd}_{\pi_j} \mathcal{G}_{ijb}; \wt{T}_{ijb} = \operatorname{sd}_{\pi_j} \wt{\mathcal{G}}_{ijb}\)
                \ENDIF % {\(\bX_{\cdot j}\) is numeric} / ...
                \STATE \(T_{jb} = \frac{1}{n} \sum_{i=1}^n T_{ijb}; \quad \wt{T}_{jb} = \frac{1}{n} \sum_{i=1}^n \wt{T}_{ijb}\)
            \ENDFOR %{\(j = 1,\ldots, p\)}
        \ENDFOR % {\(b = 1,\ldots, B\)}
        \STATE \(T_{j} = \frac{1}{B} \sum_{b=1}^B T_{jb}; \quad \wt{T}_{j} = \frac{1}{B} \sum_{b=1}^B \wt{T}_{jb}\) for \(j = 1, \ldots, p\)
        \STATE Return \(W_j = T_j - \wt{T}_{j}\)
    \end{algorithmic}
\end{algorithm}

\begin{table}[t]
\centering
\caption{Baseline simulation settings and fitted-model hyperparameters.}
\label{tab:parameters-comparison-0}
\begin{tabular}{lccc}
\toprule
Parameter & Continuous & Count & Categorical \\
\midrule
\multicolumn{4}{l}{\textit{Baseline settings}} \\
\(d\)       & 16     & 12     & 24 \\
\(n\)             & 1024   & 4096   & 4096 \\
\(\rho\)           & 0.6    & 0.6    & 0.6 \\
\midrule
\multicolumn{4}{l}{\textit{XGB PRISM}} \\
max\_depth         & 6        & 9        & 4       \\
learning\_rate     & 0.00542  & 0.01564  & 0.01580 \\
min\_child\_weight & 5.329    & 0.1006   & 0.06461 \\
subsample          & 0.8704   & 0.6967   & 0.6446  \\
colsample\_bytree  & 0.9458   & 0.8777   & 0.7796  \\
reg\_alpha         & 0.1918   & 0.3596   & 3.825   \\
reg\_lambda        & \(1.251\times10^{-5}\) & 0.001249 & 3.904   \\
gamma              & 1.877    & 4.352    & 0.08687 \\
n\_estimators      & 728      & 1950     & 199     \\
\midrule
\multicolumn{4}{l}{\textit{NN PRISM and GRIP2 (shared networks)}} \\
first\_layer\_ratio  & 0.6935                 & 1.657     & 2.935     \\
layer\_ratio         & 0.2373                 & 1.159     & 0.3130    \\
learning\_rate       & 0.06103                & 0.007220  & 0.005185  \\
epochs               & 1043                   & 599       & 431       \\
n\_warmup            & 13                     & 104       & 56        \\
n\_blocks            & 34                     & 28        & 44        \\
\bottomrule
\end{tabular}
\end{table}

\end{document}